\documentclass[10pt,journal]{IEEEtran}

\usepackage{amsmath,amsfonts}
\usepackage{graphicx}
\usepackage{array,multirow,booktabs}
\providecommand{\degree}{\ensuremath{^{\circ}}}
\usepackage{cite}    
\usepackage{url}

\begin{document}
\title{Autonomous Intracardiac Echocardiography View Acquisition by Closed-loop Robotic Control from Catheter-tip Ultrasound}

 \author{Jaeyoung Huh, Young-Ho Kim, Ankur Kapoor, Puneet Sharma, and Dorin Comaniciu%
\thanks{Jaeyoung Huh and Young-Ho Kim contributed equally to this work.}%
\thanks{All authors are with Digital Technology \& Innovation,
Siemens Healthineers, Princeton, NJ, USA.}%
\thanks{Corresponding author: Young-Ho Kim
(e-mail: young-ho.kim@siemens-healthineers.com).}}

\maketitle

\begin{abstract}
Intracardiac echocardiography (ICE) guides many cardiac interventions, yet acquiring and re-acquiring diagnostic views remains technically demanding and operator dependent because the imaging sensor is embedded in a flexible catheter moving within the beating heart. Here we present a closed-loop image-to-action robotic system for autonomous acquisition of clinically defined ICE views from catheter-tip ultrasound. Sequential ultrasound observations and a clinician-specified target view are used to estimate the current-to-target imaging relationship and generate catheter control updates. A modular perception-to-actuation architecture separates target-view inference from catheter actuation mapping, enabling operation across disposable catheter instances without external tracking during deployment, while a reliability estimate governs replanning and stopping.
We evaluated the system using ICE images and reconstructed cardiac meshes from 858 clinical cases, benchtop catheter studies, a flow-driven cardiac phantom, and two in vivo porcine experiments. In retrospective clinical evaluation, predicted imaging fans localized target anatomies with mean center-to-fan distances of 6.5--11.3 mm across six target classes. In phantom experiments, the robot acquired target views within 1--3 closed-loop replanning iterations, and in vivo experiments reproduced target-view appearances under physiological imaging conditions. These results demonstrate the feasibility of closed-loop ultrasound-driven robotic control for automated ICE view acquisition and recovery.
\end{abstract}


\section{Introduction}

Intracardiac echocardiography (ICE) is widely used in electrophysiology and structural heart interventions for real-time device guidance and anatomical assessment. However, acquiring and re-acquiring clinically meaningful views remains technically demanding and operator dependent, requiring repeated catheter manipulation. Unlike conventional ultrasound, the imaging sensor is embedded in a flexible catheter within the beating heart, so each actuation changes the subsequent observation. The resulting view-acquisition problem is partially observable, affected by cardiac motion, limited field of view, and device-to-device mechanical variability. These characteristics motivate a closed-loop strategy that infers the current-to-target view relationship from sequential ultrasound feedback and continuously updates catheter motion.

\begin{figure}[t!]
    \centering
    \includegraphics[width=\columnwidth]{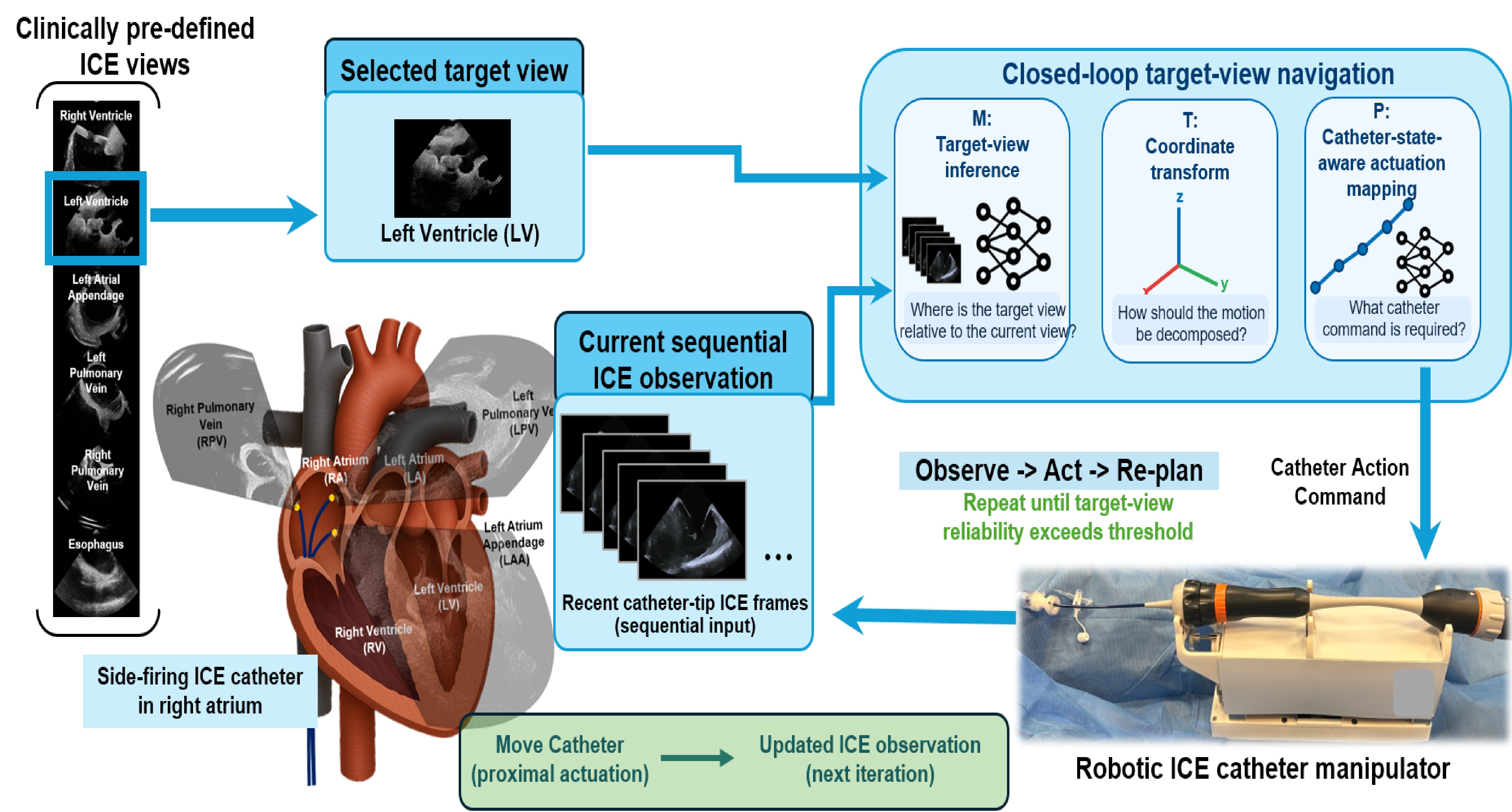}
    \caption{Overview of the proposed closed-loop target-view navigation framework. A clinically predefined ICE view is selected and held fixed as the target condition, while sequential catheter-tip ICE frames provide the current observation. The framework estimates the current-to-target imaging relationship (M), decomposes it into catheter-aligned motion components (T), and maps these components to actuation commands for the robotic ICE catheter manipulator (P). After each catheter movement, newly acquired ICE frames update the observation and are fed back to the framework, enabling repeated observe--act--re-plan iterations until the target view is reached according to the reliability-based stopping criterion. }
    \label{fig:overview}
\end{figure}

Prior robotic catheter-navigation approaches have primarily focused on localization, pose regulation, or trajectory following using external tracking or explicit geometric models~\cite{loschak16ice,jnj2023carto,fagogenis2019autonomous}. However, clinically meaningful ICE view acquisition cannot be determined from catheter pose alone and is further complicated by the nonlinear, device-dependent mapping from proximal actuation to distal imaging-plane motion. Autonomous ICE therefore requires closing the loop between catheter-tip ultrasound perception and catheter actuation, rather than regulating a predefined geometric state.

Here we present a target-conditioned, closed-loop image-to-action framework for autonomous acquisition of clinically defined ICE views. Sequential ultrasound observations are used to estimate the current-to-target imaging relationship, which is translated into catheter commands through a separate actuation model. This modular perception-to-actuation design enables operation across disposable catheter instances without external tracking or per-device calibration during deployment, while a reliability estimate supports replanning and stopping. We evaluate the framework using ICE images and reconstructed cardiac meshes from 858 clinical cases, benchtop catheter studies, a flow-driven cardiac phantom, and two in vivo porcine experiments. Together, these experiments assess target-view inference, cross-catheter actuation mapping, closed-loop robotic execution, and physiological in vivo performance. The overall target-conditioned observe--act--replan framework is illustrated in Fig.~\ref{fig:overview}.

\section{Related Work and Background}

\subsection{Robotic catheter navigation and view-guided control}

Acquiring a desired ICE view can be viewed as an active sensing problem, related to active perception~\cite{bajcsy1988active}, target-driven visual navigation~\cite{zhu2017target}, and robotic ultrasound acquisition~\cite{housden2021standardized}. Unlike conventional navigation, however, the objective is not a predefined spatial pose but an operator-recognizable anatomical view.

Prior robotic catheter-navigation systems have demonstrated automated steering, localization, and manipulation using electromagnetic tracking, geometric models, haptic feedback, and other sensing modalities~\cite{loschak16ice,jnj2023carto,fagogenis2019autonomous}. ICE-specific studies have further explored robotic catheter repositioning and image-guided assistance~\cite{zhongyu21ice,kim2022automated}, while broader cardiovascular robotics has advanced teleoperation, continuum-robot modeling, and mechanics-aware control for flexible catheters and guidewires~\cite{kesner2014robotic,duan2023technical,lee21hysteresis,debuy23separable,villard2024cosserat,amadou2024goal,kim23ai}. These approaches primarily formulate navigation in terms of externally observed device state, pose regulation, trajectory following, or predefined geometric objectives. In contrast, autonomous ICE view acquisition requires the catheter-tip ultrasound image itself to determine both how the catheter should move and whether the desired anatomical view has been reached.

Classical visual servoing similarly relies on persistent geometric image features whose motion can be tracked and related to sensor motion through an interaction model~\cite{hutchinson1996visual}. Such assumptions are difficult to satisfy in ICE because target views are defined by view-level anatomical appearance, while speckle, shadowing, cardiac motion, and nonlinear, device-variable catheter mechanics complicate stable feature tracking and fixed image-to-motion mappings~\cite{lee21hysteresis,debuy23separable,villard2024cosserat}. These characteristics motivate reasoning directly over the current-to-target view relationship from sequential ultrasound observations rather than relying on fixed geometric features or predefined catheter poses.

\subsection{Ultrasound perception and robotic ultrasound acquisition}

Learning-based methods have advanced cardiac and intracardiac ultrasound understanding, including segmentation, anatomical labeling, catheter detection, and pose estimation~\cite{mortada2023segmentation,ferreira2025self,gungor2025fully,annabestani2023machine,huh2025pose}. However, these methods primarily interpret the currently acquired image rather than use ultrasound feedback to control acquisition of the next view.

Robotic ultrasound systems have also demonstrated standardized acquisition and autonomous probe guidance, particularly in external ultrasound applications with more globally observable probes, workspaces, and anatomy~\cite{housden2021standardized,su2024fully,jiang2025ultrabot,bi2024mlrus}. ICE presents a distinct setting in which the imaging field of view is local and view dependent, and catheter motion directly changes the subsequent observation. Autonomous ICE therefore requires coupling ultrasound perception with catheter control to actively acquire a clinically meaningful target view.

\subsection{Image-to-action learning and reliability-aware autonomy}

Recent visuomotor learning methods predict robot actions directly from sensory observations using behavior cloning, latent-action models, and diffusion-based policies~\cite{jang2022bc,lynch2020learning,chi2023diffusion}, with related approaches explored in image-guided medical robotics~\cite{pore2022colonoscopy}. Direct image-to-action learning is challenging for ICE because clinical imaging datasets provide broad anatomical variability but generally lack paired robot actions, whereas robotic catheter sweeps provide actuation supervision with substantially less anatomical diversity. Together with nonlinear and device-variable catheter mechanics, this mismatch motivates a modular formulation that separates target-view inference from catheter actuation mapping rather than learning a single direct image-to-motor policy.

Reliable autonomous execution also requires estimating when navigation should continue or stop~\cite{gal2016dropout,lakshminarayanan2017simple}. We therefore incorporate predictive reliability as a convergence signal for closed-loop replanning and stopping.

\begin{figure*}[t!]
	\centering
	\includegraphics[width=0.8\textwidth]{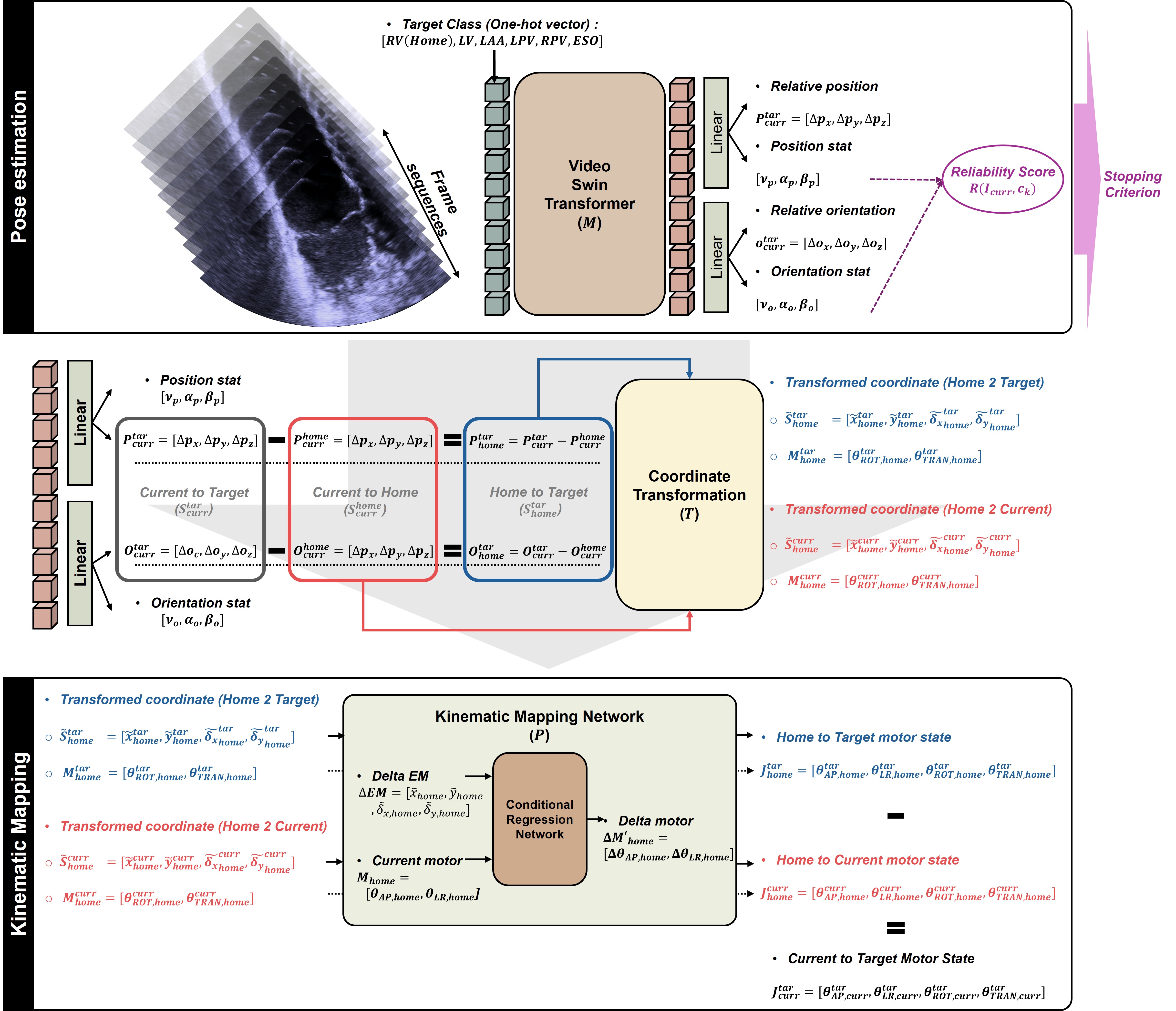}
	\caption{Overview of the proposed navigation framework. The pose-estimation model $\mathbf{M}$ predicts the relative imaging state between the current ICE observation and target view; $\mathbf{T}$ decomposes this state into catheter-aligned motion components; and the learned actuation model $\mathbf{P}$ maps the in-plane components to AP and LR motor commands.}
	\label{fig:framework}
	
\end{figure*}

\section{Materials \& Methods: Robotic System and Image-to-Action Navigation Framework}
\subsection{ICE Catheter and Robotic Manipulation Setup}

The robotic system automates a clinically repetitive ICE view-acquisition task in which a target view is selected and the catheter is iteratively repositioned using catheter-tip ultrasound feedback. The objective is to acquire an operator-recognizable ultrasound view rather than regulate a predefined catheter pose.

We use a commercially available disposable ICE catheter with a distal ultrasound array and a flexible tendon-driven bending section. The distal catheter is not instrumented with additional sensors. Accordingly, the deployed autonomous control loop does not use external tracking, electromagnetic (EM) pose feedback, or force measurements. Spatial information is inferred from two-dimensional catheter-tip ultrasound, together with the robot's own actuation state. EM measurements are used only for offline data collection, supervision, and experimental validation~\cite{jnj2023carto,loschak16ice}, and are not provided to the autonomous navigation loop during deployment.

We define a local coordinate frame at the distal ultrasound imaging sensor and represent its six-degree-of-freedom imaging state as
$S=\{x,y,z,\delta x,\delta y,\delta z\}$,
where $(x,y,z)$ denotes position and $(\delta x,\delta y,\delta z)$ denotes orientation. This state describes the imaging-sensor pose that determines the acquired ultrasound view.

The catheter is actuated by a proximally mounted robotic manipulator interfacing with the catheter handle. A tendon--sheath mechanism transmits proximal actuation to paired pull--pull tendons, enabling anterior--posterior (AP) and left--right (LR) bending. The robot additionally controls axial rotation and translation along the insertion axis. The resulting four-degree-of-freedom joint configuration is
\[
J=(\theta_{AP},\theta_{LR},\theta_{ROT},d_{TRAN}),
\]
where $\theta_{AP}$ and $\theta_{LR}$ denote bending, $\theta_{ROT}$ axial rotation, and $d_{TRAN}$ axial translation.

During operation, the robot observes $J$ but not the distal catheter pose or contact state, resulting in a partially observable control problem. Navigation begins from a reproducible, clinically recognizable \textit{home view}, which provides an anatomical reference for subsequent target-conditioned, closed-loop view acquisition using catheter-tip ultrasound feedback.

\subsection{Problem Definition: Target-view acquisition as an image-to-action control problem}
\label{sec:problem_definition}

We formulate ICE navigation as target-conditioned view acquisition rather than distal catheter pose regulation. A predicted relative imaging state serves as an intermediate representation linking catheter-tip ultrasound observations to robot-side actuation commands. Given the current image $I_{curr}$ and target view class $c_k$, the target is represented by a one-hot vector, with $c_1$ denoting the \textit{home view}:
\begin{equation}
    C_1=[1,0,0,0,0,0].
\end{equation}

The pose-estimation model $\mathbf{M}$ predicts the relative transformation between the current and target views. Using the home view as a common reference, we estimate
$S_{curr}^{home}=\mathbf{M}(I_{curr},c_1)$ and compute
\begin{equation}
    S_{home}^{tar}
    =\mathbf{M}(I_{curr},c_k)
    -\mathbf{M}(I_{curr},c_1),
    \qquad k=1,\ldots,6.
\end{equation}

The transformation module $\mathbf{T}$ decomposes the estimated relative pose into in-plane translation $(x,y)$, axial translation $z$, and rotation. Axial translation and rotation are applied directly, whereas $(x,y)$ is mapped to anterior--posterior (AP) and left--right (LR) bending coordinates through a learned, condition-aware actuation model $\mathbf{P}$. The model is trained offline using electromagnetic (EM) measurements as proxy supervision, but does not require EM sensing during deployment.

The corresponding joint configurations are
{\small
\begin{equation}
    \begin{split}
    J_{home}^{curr} &= \mathbf{P}\!\left(\mathbf{T}(S_{home}^{curr})\right),\\
    J_{home}^{tar}  &= \mathbf{P}\!\left(\mathbf{T}(S_{home}^{tar})\right),
    \end{split}
\end{equation}
}
and the required relative command is
{\small
\begin{equation}
    J_{curr}^{tar}
    =J_{home}^{tar}-J_{home}^{curr}.
\end{equation}
}

The relative pose therefore serves as a control-relevant intermediate representation, rather than a deployment measurement or clinical endpoint, for translating a desired ultrasound view into catheter motor commands. The overall mapping $\mathbf{M}\rightarrow\mathbf{T}\rightarrow\mathbf{P}$ is illustrated in Fig.~\ref{fig:framework}.

\subsection{Technical details: Modular perception-to-actuation architecture}

The framework comprises three modules (Fig.~\ref{fig:framework}): 
target-view inference $\mathbf{M}$, coordinate transformation $\mathbf{T}$, 
and kinematic mapping $\mathbf{P}$. Clinical ICE data provide broad 
anatomical variability but generally lack paired robot actions, whereas 
robotic catheter sweeps provide actuation supervision with more limited 
anatomical diversity. We therefore train $\mathbf{M}$ and $\mathbf{P}$ 
separately and link them during closed-loop execution.

\subsubsection{Target-view inference from sequential catheter-tip ultrasound}

We use a Video Swin Transformer~\cite{liu2022video} to estimate the 
relative transformation between the current ICE sequence and a specified 
target view. The input is an ICE sequence of size $H\times W\times T$, 
conditioned on an embedded target-view class. The network outputs relative 
position and orientation together with evidential parameters 
$(\mu,\nu,\alpha,\beta)$ for predictive reliability.

For confidence-aware navigation, we adopt Deep Evidential Regression
~\cite{amini2020deep}, which estimates a Normal--Inverse--Gamma (NIG) 
distribution in a single forward pass. Reliability is used as a 
model-derived convergence signal rather than a certified safety metric. 
Aleatoric and epistemic uncertainties are computed as

{\small
\begin{equation}
    \begin{split}
        \sigma_{alea}^{2} =& \frac{\beta}{(\alpha -1)}, \quad (\alpha>1)\\
        \sigma_{epist}^{2} =&  \frac{\beta}{\nu (\alpha -1)}, \quad (\alpha>1)\\
        \sigma_{total}^{2} =& \sigma_{alea}^{2} + \sigma_{epist}^{2}, \\
        R(I_{curr},c_{k})=& \frac{1}{1+\epsilon \sigma_{total}^{2}}, \quad k=1,...,6
    \end{split}
\end{equation}
}
For each position and orientation component, $\epsilon$ is scaled using
the variance of the training data to normalize reliability across motion
dimensions. The final reliability score is computed by averaging the
normalized position and orientation reliability scores.

The network is trained with the evidential negative log-likelihood and
regularization objective:
{\small
\begin{equation} 
    \begin{split} 
        l_{nll} =& NLL(S_{curr}^{tar},\hat{S_{curr}^{tar}}, \nu, \alpha, \beta),\\ l_{reg} =& (S_{curr}^{tar}-\hat{S_{curr}^{tar}})*(2*\nu + \alpha), \\
        l_{total} =& l_{nll} + \lambda * l_{reg}, 
    \end{split} 
\end{equation}
}
where $\lambda$ controls the trade-off between prediction accuracy and 
evidential regularization.

\subsubsection{Coordinate decomposition for catheter actuation}

\begin{figure}[t]
  \center
	\includegraphics[width=0.5\columnwidth]{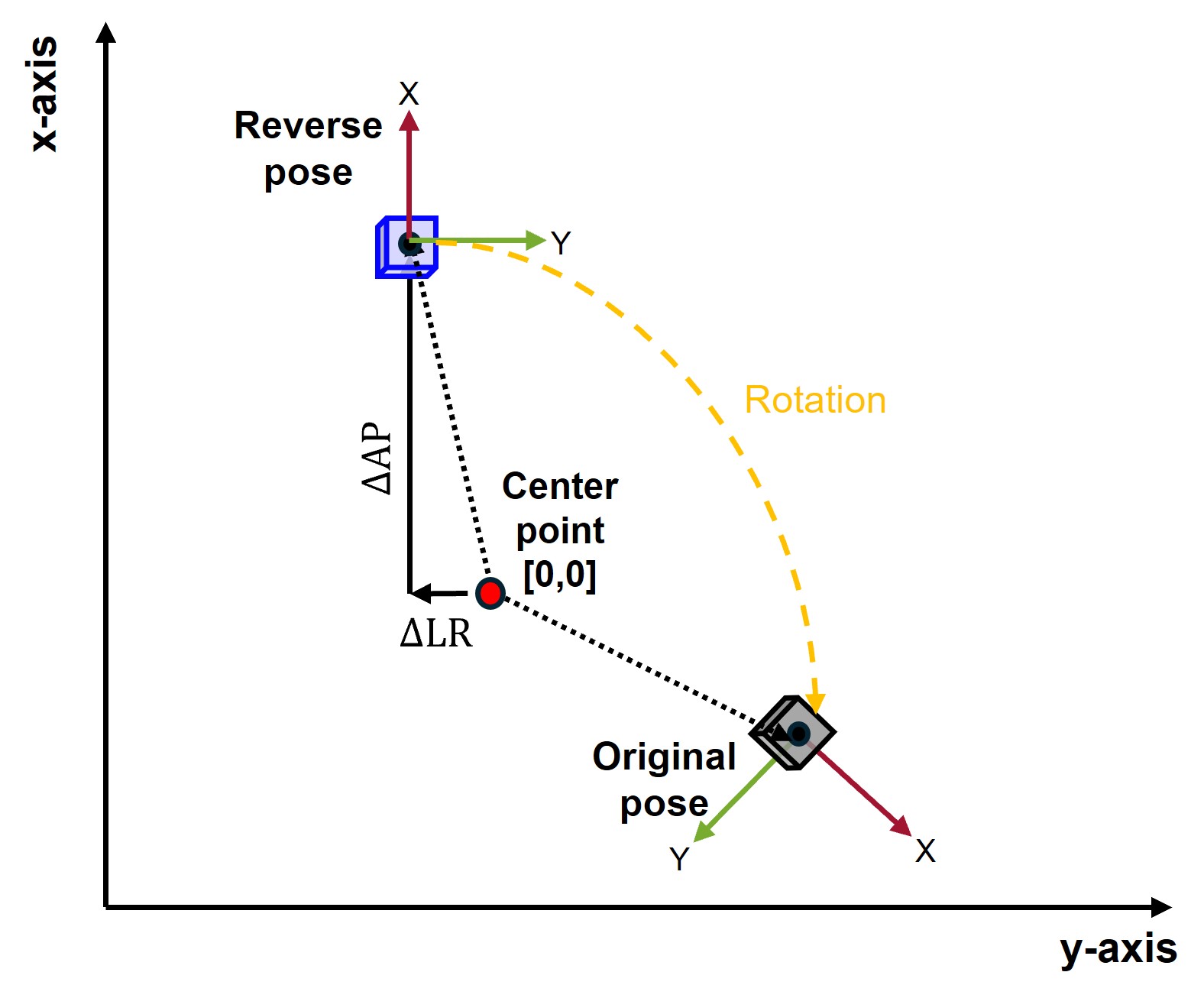}
    \caption{Details of coordinate decomposition:
    The black box denotes the home-referenced estimated relative pose. The blue box shows the revised pose obtained by undoing the in-plane rotational component, aligning the pose to a zero in-plane rotation. This operation decouples the planar translation components from orientation, enabling recovery of the in-plane displacements used for AP and LR motor mapping.
    }
	\label{fig:cordtransform}
    
\end{figure}

The predicted relative pose must be expressed in coordinates aligned with
the catheter's physical actuation axes. Axial translation and rotation are
applied directly, whereas the in-plane $(x,y)$ components are used to
generate AP/LR bending commands. Because these planar components are
coupled with orientation, we remove the in-plane rotational component in
the home-view reference frame before motor mapping
(Fig.~\ref{fig:cordtransform}). The resulting planar displacements provide an
orientation-decoupled representation for AP/LR actuation.

\subsubsection{Kinematic mapping under disposable catheter variability}

\begin{figure}[b!]
  \center
	\includegraphics[width=0.8\columnwidth]{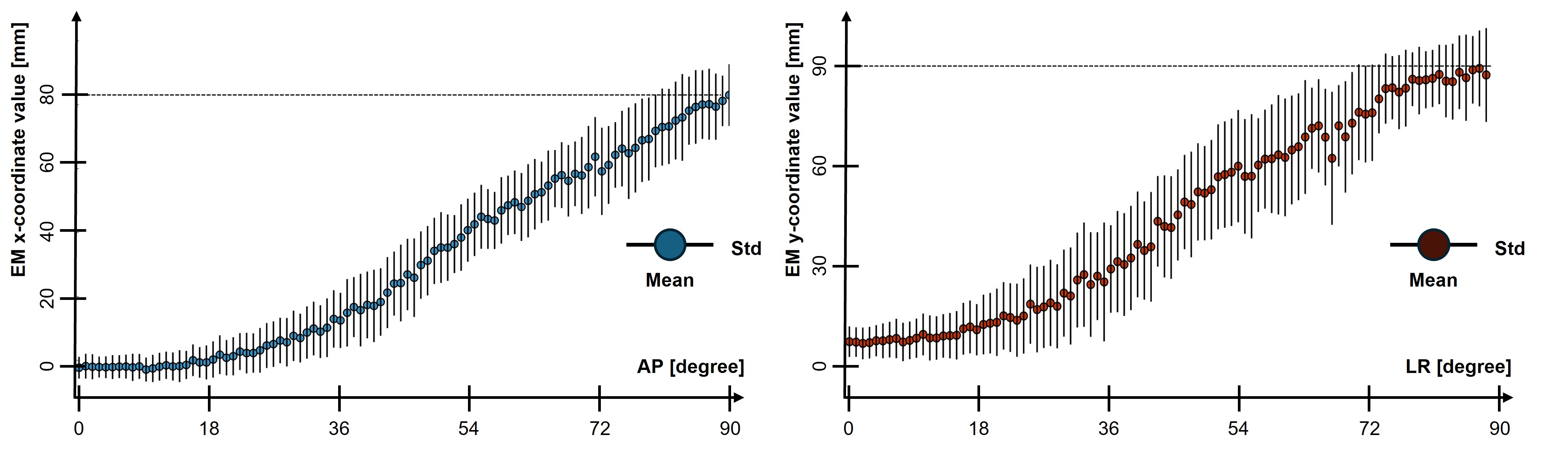}
	\caption{Distribution of EM values with respect to AP and LR variations. The left plot shows EM values along the x-axis as the AP motor status changes, while the right plot shows EM values along the y-axis as the LR motor status varies.}
	\label{fig:em_variability}
\end{figure}

Disposable ICE catheters exhibit catheter-to-catheter variability due to
manufacturing tolerances, material compliance, and nonlinear tendon--sheath
mechanics. Nevertheless, EM measurements reveal structured
catheter-family-level relationships between AP/LR actuation and distal
motion, with increasing variability at larger deflections
(Fig.~\ref{fig:em_variability}). We therefore learn a condition-aware
family-level mapping rather than performing device-specific calibration.

To capture nonlinear actuation behavior across operating conditions, we
train the mapping using randomly paired samples from EM--motor sweep
data. Each pair defines a relative displacement and corresponding motor
adjustment, exposing the model to diverse motor states and catheter
responses. The current motor configuration is included as a conditioning
variable, allowing the model to distinguish similar distal displacements
arising from different operating points. At deployment, the AP/LR motors
are initialized at the home configuration, $[AP,LR]=[0,0]$.

Given the transformed relative pose
$(\widetilde{x},\widetilde{y},
\widetilde{\delta}_x,\widetilde{\delta}_y)$
and current motor state $M$, the conditional regression network
$\mathbf{P}$, implemented as a multilayer perceptron (MLP), predicts the
required AP/LR motor adjustment:
\begin{equation}
\Delta M'_{home}
=
\mathbf{P}\left(
M,
(\widetilde{x},\widetilde{y},
\widetilde{\delta}_x,\widetilde{\delta}_y)
\right),
\end{equation}
where
$\Delta M'_{home}
=
[\Delta\theta_{AP,home},\Delta\theta_{LR,home}]$.
The model is trained using mean-squared error on the AP/LR motor
adjustments and deployed without distal pose sensing or per-device
calibration.

\section{Implementation Details}

\begin{figure}[t]
  \center
	\includegraphics[width=\columnwidth]{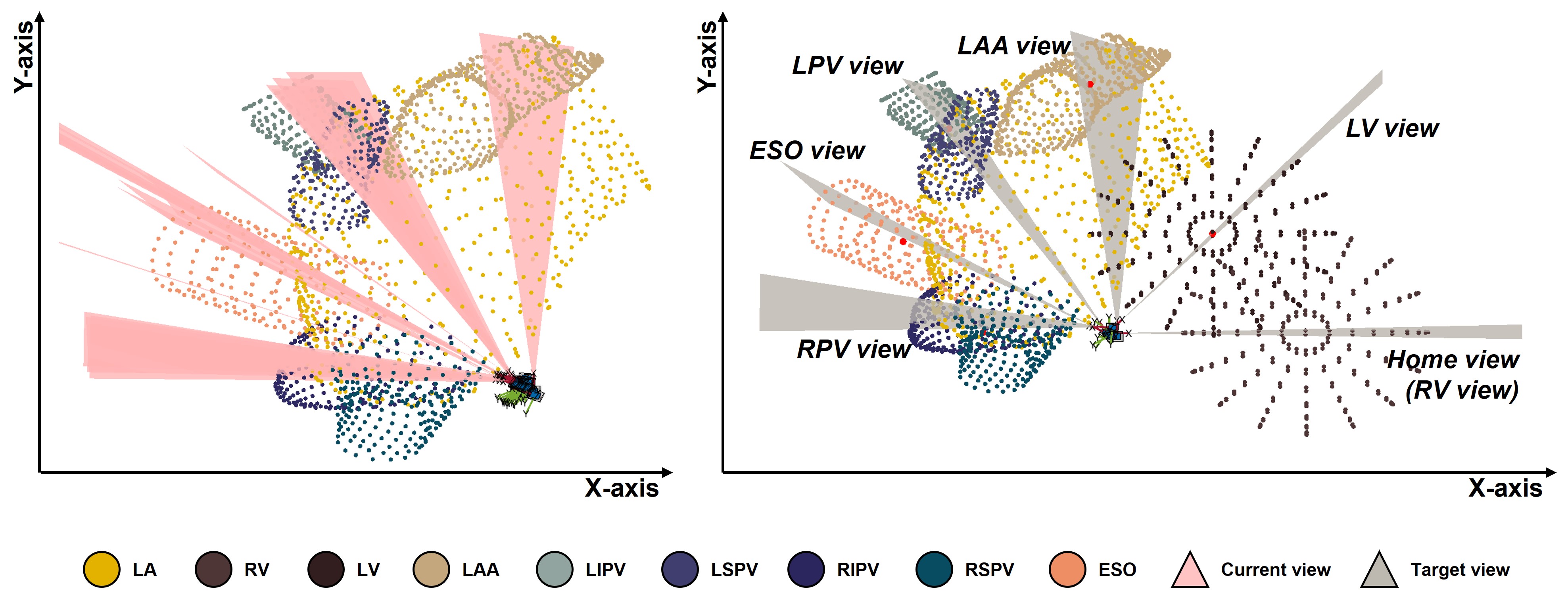}
	\caption{Dataset normalization and target generation process. In the left panel, the red triangles indicate the view locations for a single subject. In the right panel, the gray triangles represent the selected target views for each class across all subjects.}
	\label{fig:dataset}
    
\end{figure}

\subsection{Data acquisition and Preprocessing}
\subsubsection{Data acquisition}

Scalable anatomical structures were extracted from ICE images using the CARTO mapping system \cite{jnj2023carto}, collected in real clinical procedures. The retrospective clinical dataset consisted of de-identified ICE imaging and CARTO-derived anatomical data made available for research use. No identifiable patient information was available to the investigators. As shown in Figure\,\ref{fig:dataset}, the CARTO dataset comprises ICE images, corresponding pose information, and reconstructed cardiac meshes from 858 subjects. It is partitioned into 793 subjects for training, 25 for validation, and 40 for testing, yielding a total of 341,800, 11,754, and 24,557 frames from 3,283, 131, and 263 clips, respectively.

To support training of the kinematic mapping framework, we also constructed an in-house EM--motor paired dataset. Two EM sensors were affixed to each ICE catheter---one at the bending start and the other at the transducer---while randomized sinusoidal motions were applied to the AP and LR motors. Transducer poses were normalized relative to the bending start point to ensure consistent reference frames. Data were collected from 10 distinct catheters, divided into 6, 1, and 3 sets for training, validation, and testing, respectively. Each set contained thousands of sequences, resulting in 321,490 training, 15,130 validation, and 25,190 test cases.

This combination of clinical ICE data and systematically sampled EM--motor sequences provides a rich, physiologically grounded dataset for learning robust pose estimation and motor control under realistic variability.

\subsubsection{Data preprocessing}
To ensure consistency across subjects and support learning of relative poses from the current to target view, we normalized all datasets based on the transducer's own pose. This procedure defines a unified reference frame for both position and orientation, enabling the network to focus on relative transformations rather than absolute anatomical coordinates.

For target selection, we identified the mesh structure most clearly visualized by the ICE fan for each subject, i.e., the frame where the fan was closest to the mesh center. In the right panel of figure\,\ref{fig:dataset}, the light gray fan illustrates the selected target frame for a representative subject. Because the original CARTO dataset does not include meshes for the RV and LV, we estimated their positions based on the relative spatial relationships among the available structure mesh centers. This approach provides a consistent and physiologically grounded set of target poses for training and evaluation.

\subsection{Training details}
The $\mathbf{M}$ was trained end-to-end for 24 epochs with a batch size of 80 and a learning rate of 1e-4. The input images were resized to $224 \times 224$ pixels. The $\mathbf{P}$ was trained for 10 epochs with a batch size of 1024 and the same learning rate. All training processes were conducted using PyTorch on four NVIDIA A100 GPUs.

\section{Experiment}
\label{sec:result}
We evaluate our framework in three clinically relevant scenarios: (1) benchtop evaluation using real ICE image data for each module, (2) physical robotic validation on an anatomically accurate phantom, and (3) in vivo validation using a porcine cardiac model.

\subsection{Benchtop Evaluation with Clinical Data}
\subsubsection{Relative pose estimation network}
For clinical data evaluation, we used a held-out ICE test set to assess view navigation accuracy under realistic anatomical and imaging conditions. The proposed method was evaluated on 25,190 test cases, each comprising ground-truth pose information and the corresponding cardiac mesh.

\begin{figure}[t]
\center
\includegraphics[width=\columnwidth]{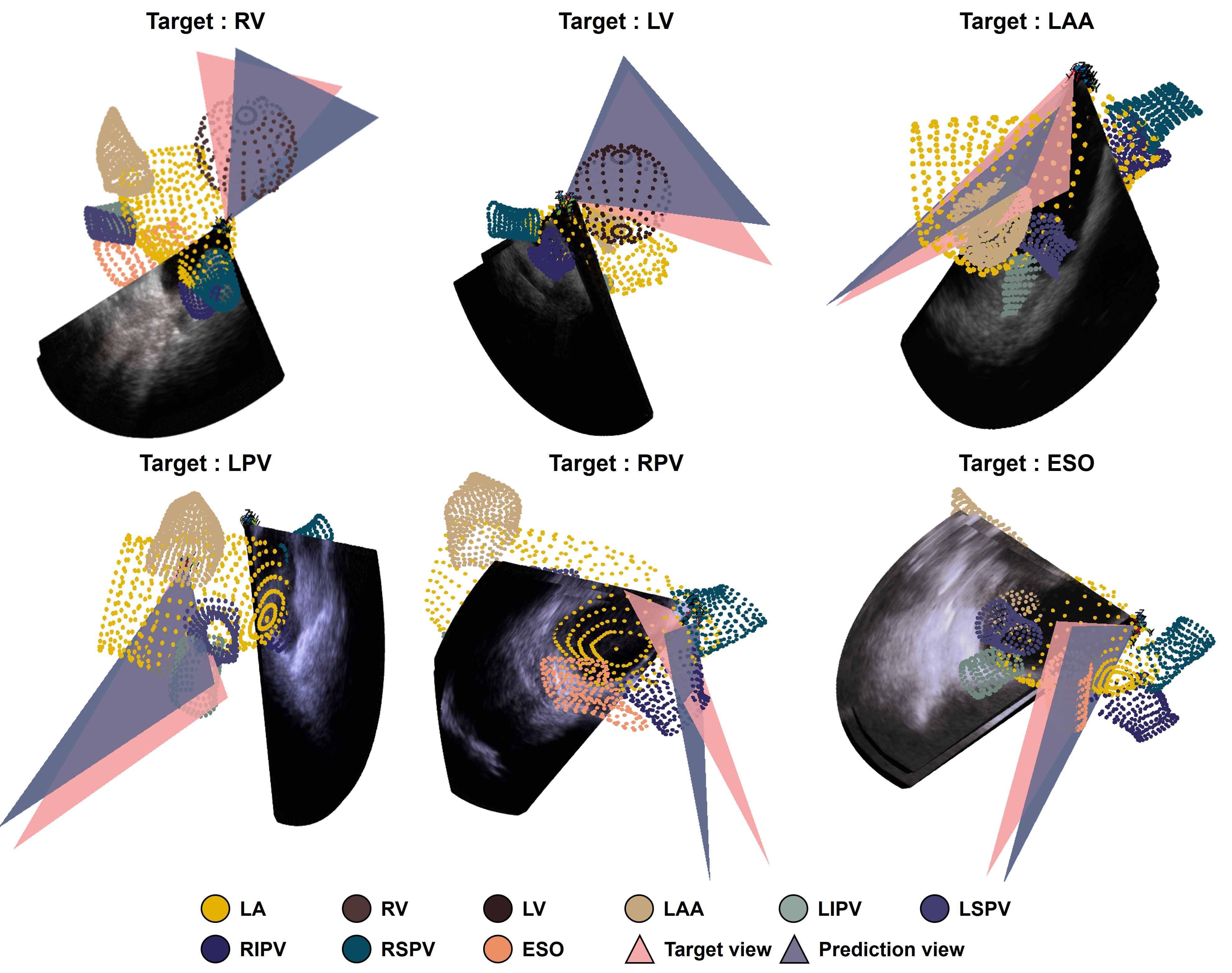}
\caption{Qualitative visualization of benchtop evaluation results in 3D space. Red triangles denote reference US fan positions, and blue triangles indicate predictions from the relative pose estimation network.}
\label{fig:qualitative}
\end{figure}

\paragraph{Visualization in 3D space}
Figure\,\ref{fig:qualitative} shows representative predicted and reference
US fan poses. Predicted fans consistently intersected the intended
target regions and closely aligned with the reference views.

\paragraph{{Center-to-Fan distance distribution}}
We quantified target localization using the distance between the
predicted imaging fan and each target-mesh center.

{Table\,\ref{table:dist_dist} summarizes these distances together
with representative anatomical dimensions reported in the
literature~\cite{rudski2010guidelines,lang2015recommendations,van2014geometry,klimek2016normal,kim2005pulmonary,spencer2015changes}. Across all target classes, the predicted
fans remained within the scale of the corresponding anatomical
structures, supporting localization of the intended target regions.}

The distance from the center to the boundary is taken as half of the structural size. For the esophagus, which has a cylindrical shape, the size is characterized by its cross-sectional diameter. Our method accommodates intersections with a tilted acceptance boundary, which may extend beyond the nominal structure. Overall, the results show that the average distance between the predicted fan and the target center is consistently smaller than half the anatomical radius, demonstrating that the estimated US fans are accurately aligned and reliably positioned within the vicinity of the intended structures.

\begin{table}[t]
    \caption{The mean and standard deviation of the center-to-target distance distribution for each target anatomy along with its actual size. ([mm])} 
    \label{table:dist_dist}
    \resizebox{\columnwidth}{!}{
        \begin{tabular}{c|cccccc}
		\toprule 
            &  RV & LV  & LAA & LPV  & RPV & ESO \\ 
            \midrule
		Structure size &  $\sim$ 42  & 31.5 $\sim$ 54.3 & 18$\sim$22   & 20 $\sim$ 45 & 23$\sim$35 & 15$\sim$20 \\ 
		Distance & 9.78 (8.70)   & 8.71 (8.12) & 10.60 (8.48)  & 9.04 (8.80) & 6.52 (6.90) & 11.28 (9.75) \\ 
            \bottomrule
		\end{tabular}}
\end{table}

\begin{figure}[t!]
  \center
	\includegraphics[width=\columnwidth]{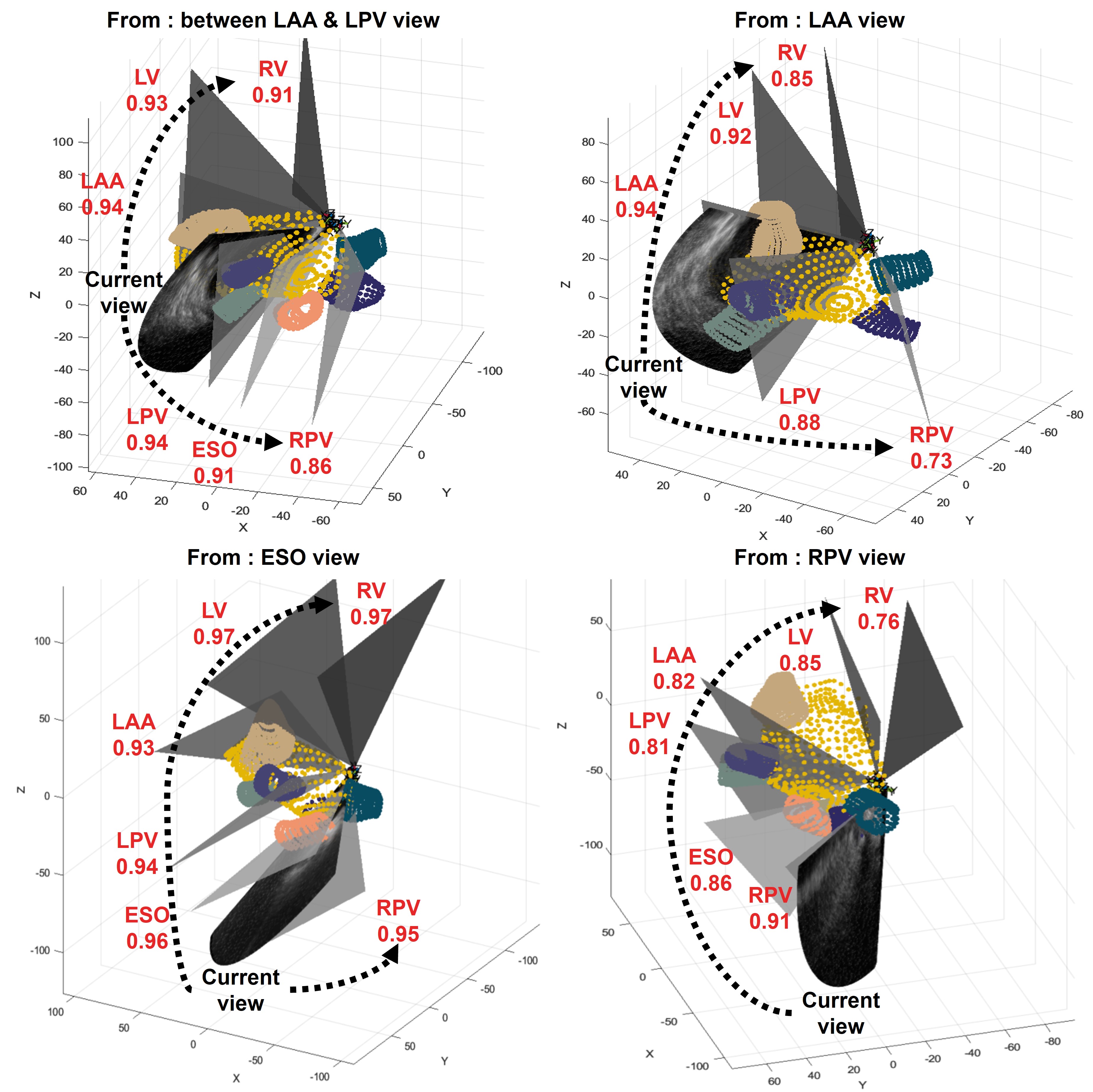}
	\caption{Reliability score visualization. The red text indicates the score for each target, and the black dotted arrows show the direction of fan movement. Each gray triangle represents a predicted fan from the current view to a target.}
	\label{fig:reliability}
\end{figure}

\paragraph{Reliability analysis}
\label{sec:reliability_carto}

To quantitatively assess the reliability of model predictions, we computed the evidential regression parameters $\nu$, $\alpha$, and $\beta$ for pose estimation, following the approach of \cite{amini2020deep}. The resulting reliability scores were evaluated using both the CARTO dataset and in vivo animal data (Section~\ref{sec:animal}).

Figure\,\ref{fig:reliability} illustrates reliability scores for multiple starting views relative to each target class. For example, in the upper-left panel, the current view is positioned between the LAA and LPV. Reliability scores for predictions toward each target are indicated in red, with each panel corresponding to a distinct starting view.

As expected, reliability tends to be higher when the current view is closer to the target in practice and decreases progressively for more distant targets. Notably, RV and LV predictions occasionally exhibit elevated reliability scores even from distant views, likely due to dataset imbalance, as these paired structures are more frequently represented.

These results demonstrate that the model can provide real-time feedback on navigation progress, enabling dynamic trajectory adjustments. Importantly, the reliability score serves as a model-derived confidence measure that empirically correlates with proximity to the target and can therefore be used as a stopping criterion, supporting efficient convergence toward the intended target while minimizing unnecessary corrective movements.

\begin{table}[t]
    \caption{Error between the predicted pose and the ground-truth for each SOTA algorithm ([mm]/[degree] error)}
    \label{table:comparison_front}
        \resizebox{\columnwidth}{!}{
        \begin{tabular}{cc||cc|cc}
		\toprule 
             &  frames & Position error  & Orientation error & GFLOPs  & Parameters [M] \\ 
            \midrule
		\multirow{2}{*}{Video Swin Transformer} & \multirow{2}{*}{single}   & 6.22 & [12.34, 4.38, 4.74]   &  \multirow{2}{*}{5.9} & \multirow{2}{*}{88.1} \\ 
        \cite{liu2022video} & (1 frame) & (3.72)  &  ([13.90, 5.22, 7.19])  & & \\
        \multirow{2}{*}{ViViT} &  \multirow{2}{*}{multi}      & 6.32 & [13.12, 4.80, 5.00]  & \multirow{2}{*}{114} & \multirow{2}{*}{88.9} \\
        \cite{arnab2021vivit} & (8 frames) & (3.73)  &  ([17.50, 5.43, 8.68])  & & \\
        \multirow{2}{*}{Timesformer} &  \multirow{2}{*}{multi}      &  6.32 & [13.12, 4.80, 5.00]  & \multirow{2}{*}{65} & \multirow{2}{*}{121.4} \\
        \cite{bertasius2021space}&  (8 frames)& (4.22)  &  ([14.52, 6.00, 7.49])  & & \\
        \multirow{2}{*}{VideoMAE (ViT-B)} &  \multirow{2}{*}{multi}      & 5.28 & [11.22, 3.86, 4.36]  & \multirow{2}{*}{181} & \multirow{2}{*}{86} \\
         \cite{tong2022videomae}&  (16 frames)& (3.57)  &  ([13.74, 5.03, 7.19])  & & \\
        \multirow{2}{*}{VideoMAE v2(ViT-B)} &  \multirow{2}{*}{multi}      & 6.19 & [12.63, 4.40, 4.63]  & \multirow{2}{*}{181} & \multirow{2}{*}{86} \\
        \cite{wang2023videomae} &  (16 frames )& (4.14)  &  ([14.59, 5.62, 7.73])  & & \\
        \multirow{2}{*}{Video Swin Transformer} & \multirow{2}{*}{multi} & 5.51& [13.17,3.99, 4.45]  & \multirow{2}{*}{5.9} & \multirow{2}{*}{88.1} \\
        \cite{liu2022video} & (8 frames) & (3.68)  &  ([14.93, 5.27, 7.21])  & & \\
        \bottomrule
		\end{tabular}
        }
\end{table}

\paragraph{Comparison with baseline algorithms}
To further benchmark performance, we compared our approach against several state-of-the-art (SOTA) video processing models by measuring errors between predicted poses and ground-truth data.

Our method builds on the Video Swin Transformer \cite{liu2022video}, adapted to process temporal sequences of ICE images. To highlight the advantage of temporal modeling, we first compared against a single-frame baseline, created by replicating the same image across input channels to match the sequence length. We also evaluated recent efficient video architectures, including ViViT, Timesformer \cite{arnab2021vivit, bertasius2021space} and self-supervised video models such as VideoMAE \cite{tong2022videomae, wang2023videomae}. All baselines were retrained on our dataset using official implementations. To capture a full cardiac cycle, 8 frames were used as input for all models, whereas pretrained VideoMAE models were originally trained on 16-frame inputs.

Table\,\ref{table:comparison_front} summarizes the results. Most video-based methods achieved broadly comparable performance, with minor differences. Among them, the Video Swin Transformer demonstrated the lowest computational cost in terms of GFLOPs, a critical factor for real-time deployment in interventional systems. Our method strikes a favorable balance, improving predictive accuracy while maintaining computational efficiency, highlighting its potential for clinical robotic integration.

We further compared multi-frame versus single-frame strategies. Although single-frame models achieved similar aggregate metrics, their predictions were less temporally stable across frames. Such instability could pose risks in clinical settings, potentially leading to erratic catheter motion---a limitation further explored in the in vivo experiments described in Section\,\ref{sec:animal}.

\begin{figure}[t!]
  \center
	\includegraphics[width=\columnwidth]{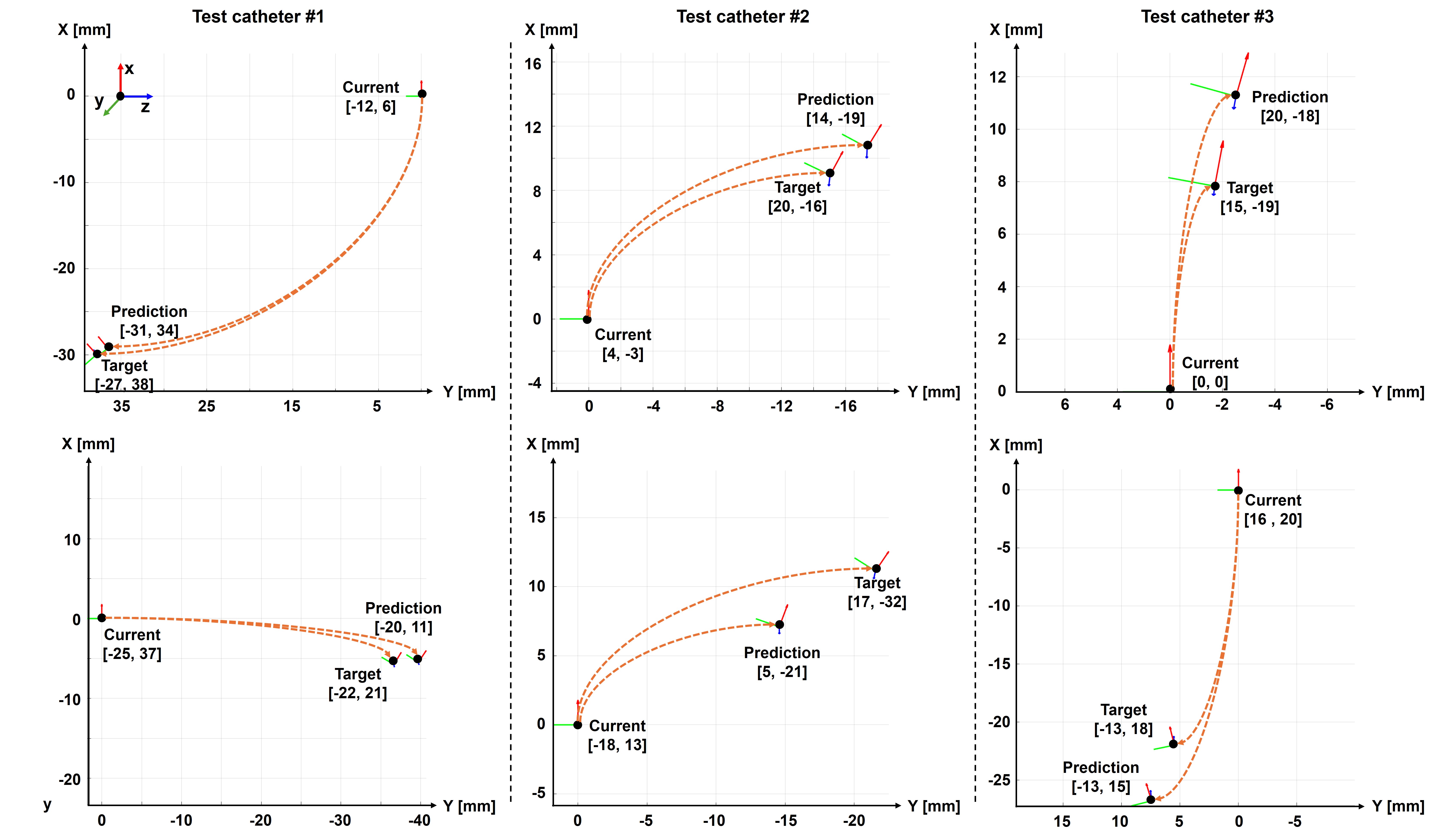}
	\caption{Visualization of predicted and target poses in 3D space. Each column represents a different catheter, and the orange arrows indicate the direction from the current pose to the proposed or target pose.}
	\label{fig:rear_qualitative}
\end{figure}

\subsubsection{Pose-to-Motor Mapping Network}

\paragraph{Visualization in 3D space}
Figure\,\ref{fig:rear_qualitative} presents representative qualitative results from the proposed pose-to-motor mapping network. Each column corresponds to a distinct catheter. The ``current'' entry indicates the initial motor configuration and associated EM pose, while the orange arrow represents the direction toward the target pose. The ``prediction'' denotes the estimated catheter pose and corresponding motor values $[AP,LR]$. All visualizations are normalized to the current pose coordinate frame. As shown, the predicted poses closely track ground-truth targets across all catheter cases, particularly when the predicted motor values align with the true motor settings, demonstrating accurate and catheter-specific mapping.

\paragraph{Error analysis relative to ground truth}
We evaluated the network's performance by measuring the error between predicted and ground-truth motor values. The test set included three catheters with mechanical characteristics distinct from those used in training. Each catheter's sweeping dataset contained 6,228, 6,275, and 6,269 paired motor and EM sensor readings, respectively. Since our method aims to estimate relative values, two samples were randomly selected during evaluation to define a source (current) pose and a target pose. The relative EM readings and current motor values were then used to predict the target motor configuration.

Motor error was defined as the deviation between predicted and ground-truth motor values, while EM error assessed alignment of catheter tip positions with intended targets. Predicted EM positions were obtained via nearest-neighbor lookup from the sweep dataset.

To benchmark performance, we compared our conditional regression model with two alternative approaches:
\begin{itemize}
    \item Relative EM to relative motor (without current motor condition): directly estimating relative motor values from relative EM inputs, without incorporating current motor values.
    \item Absolute EM to absolute motor (without current motor condition): directly mapping absolute EM values to motor values, under the simplifying assumption of a straight baseline configuration ($[AP, LR] = [0,0]$).
\end{itemize}
Motor errors for each method are summarized in Table \ref{table:rear_error}. The proposed method consistently achieved low motor and EM errors, demonstrating accurate mapping even with heterogeneous catheter dynamics. In contrast, both baseline approaches exhibited substantially higher errors, indicating that naive regression fails to capture catheter-specific mechanical behavior. These results confirm that our network generalizes across catheters with diverse characteristics, supporting robust deployment in real-world clinical settings.

\begin{table}[t!]
    \caption{Mean and std of errors in motor and em value for each test catheter.}
    \label{table:rear_error}
    \resizebox{\columnwidth}{!}{
        \begin{tabular}{cc||ccc}
		\toprule 
           &  &  Test Catheter $\#1$ & Test Catheter $\#2$  & Test Catheter $\#3$ \\ 
            \midrule
		\multirow{4}{*}{Proposed} & \multirow{2}{*}{Motor error} &  [13.49$\degree$, 9.85$\degree$] & [8.88$\degree$, 6.42$\degree$] & [13.09$\degree$, 10.13$\degree$] \\ 
        & [AP, LR] &  ([8.34, 6.94])  &  ([6.89, 4.87]) & ([10.17, 9.18])  \\ \cmidrule{2-5}
		(relative, w current motor value) & \multirow{2}{*}{EM error} & 13.73 [mm]  & 12.50 [mm] & 17.25 [mm] \\ 
        & &  (8.85)   &  (7.91) &  (12.19)\\  \cmidrule{1-5}
       \multirow{2}{*}{EM to motor} & \multirow{2}{*}{Motor error} &  [35.44$\degree$, 33.76$\degree$] & [35.14$\degree$, 33.29$\degree$] & [34.99$\degree$, 34.52$\degree$] \\ 
       (relative, w/o current motor value)  & [AP, LR] &  ([25.15, 24.00])  &  ([25.12, 23.85]) & ([25.44, 25.06])  \\ \cmidrule{1-5}
       \multirow{2}{*}{EM to motor} & \multirow{2}{*}{Motor error} &  [27.67$\degree$, 25.80$\degree$] & [27.58$\degree$, 25.77$\degree$] & [27.58$\degree$, 26.36$\degree$] \\ 
       (absolute, w/o current motor value) & [AP, LR] &  ([18.68, 17.54])  &  ([18.65, 17.56]) & ([19.12, 18.58])  \\ 
        \bottomrule
		\end{tabular}
    }
\end{table}

\subsection{Evaluation in Clinically Realistic Phantom Environment}
\label{sec:phantom}

\begin{figure}[t!]
    \centering 
    \includegraphics[width=\columnwidth]{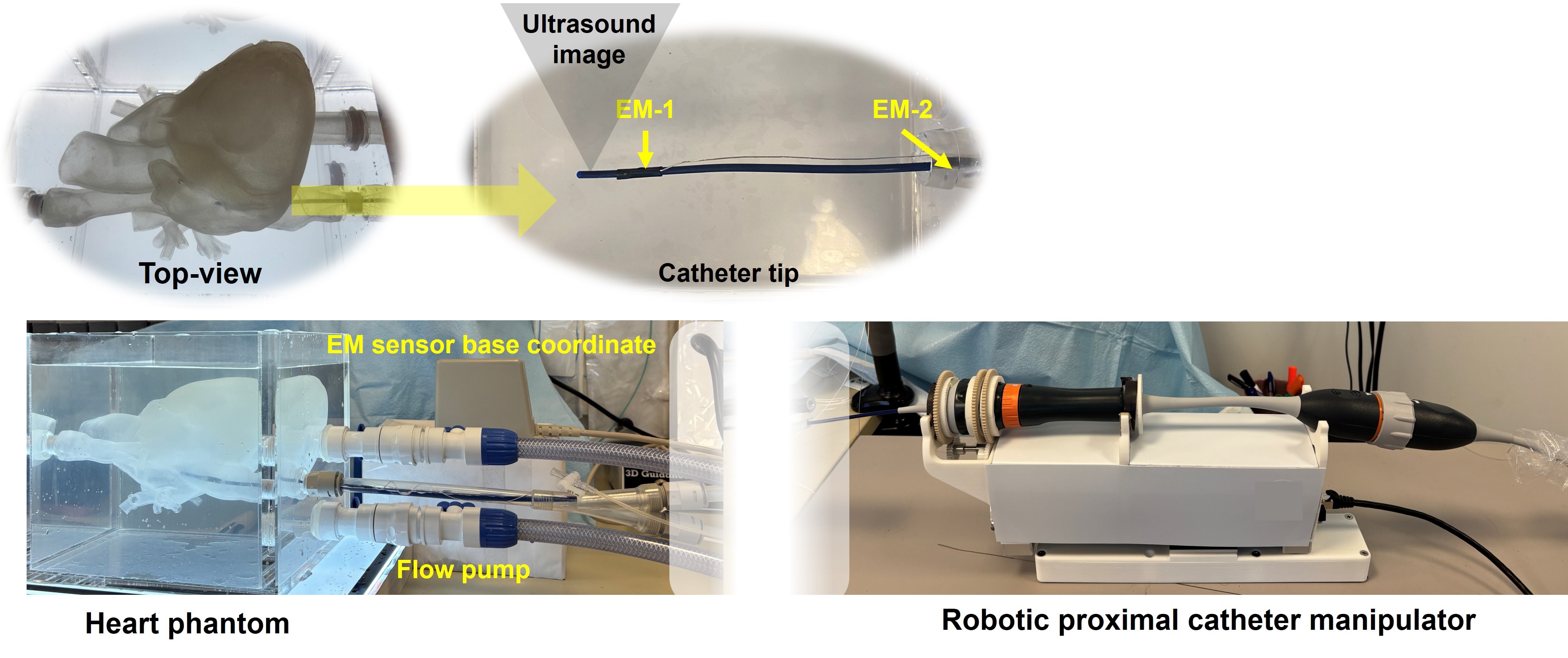}
    \caption{Experimental setup showing an anatomically accurate heart phantom (left) and a proximally actuated catheter robot (right). The catheter is inserted via a vascular port simulating femoral access. ICE images are acquired at the tip, while two EM sensors on the bending section provide reference poses for validation. The robot actuates four degrees of freedom from the proximal handle.}
    \label{fig:phantom_setup}
\end{figure}

\paragraph{Experiment setup}
For physical validation in a phantom, we constructed a hydrogel-based cardiac phantom integrated with a physiological flow loop and a motorized, proximally actuated catheter robot (Figure\,\ref{fig:phantom_setup}). The phantom reproduces key cardiac chambers, while the catheter is introduced via a vascular access port mimicking femoral entry. The robotic system controls four degrees of freedom at the handle---bending, rotation, and insertion---while two EM sensors mounted on the bending section provide ground-truth pose measurements for validation. These EM measurements were recorded for evaluation only and were not provided to the autonomous navigation policy during closed-loop execution.

The phantom model replicates the RA, RV, LV, LA, LAA, LPV, and RPV, excluding the esophagus (ESO). Accordingly, performance was evaluated on five target classes. Clinically relevant views were manually identified and paired with corresponding EM measurements to define ground-truth targets. We evaluated two navigation scenarios: (i) clinically defined view--to--defined view and (ii) random view--to--defined view.

\begin{figure}[t!]
  \center
	\includegraphics[width=\columnwidth]{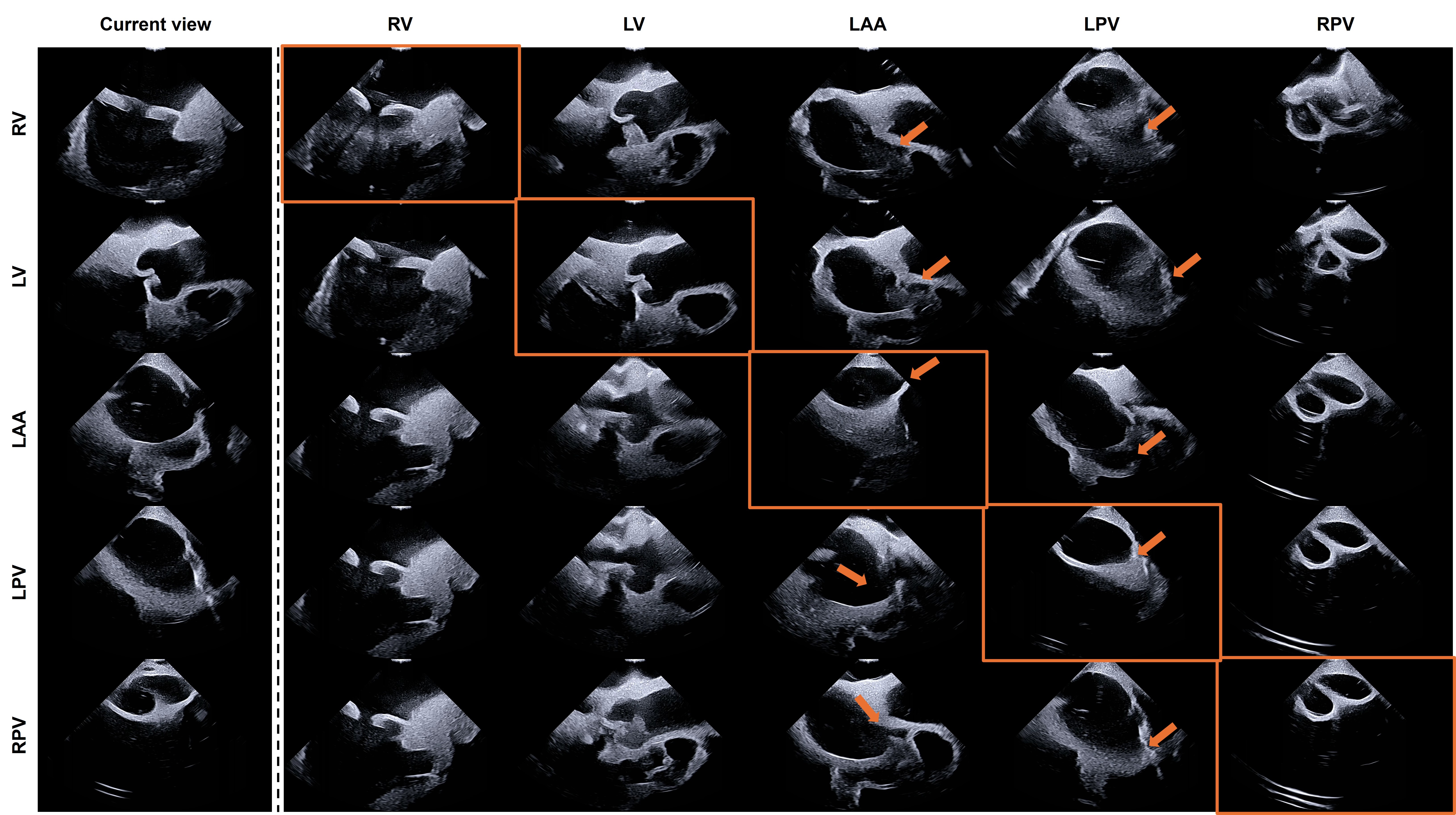}
	\caption{Representative results of the proposed method for navigation between clinically defined views. The first column shows the current view image for each clinically defined view, while the remaining columns present the result images for each target. The orange box highlights the case of navigating from a view to itself, and the orange arrows indicate the LAA and LPV regions.}
	\label{fig:phantom}
\end{figure}

\paragraph{Clinically defined view--to--defined view}
To initialize a clinically defined view, the image closest to the target view was manually selected, after which robotic navigation was performed. Figure~\ref{fig:phantom} presents representative results. Each row in the first column shows the current view, with subsequent columns showing the final view after navigation toward each target. Diagonal entries correspond to navigation from a view to itself. Orange arrows highlight LAA and LPV regions.

The proposed method consistently achieved accurate navigation toward the intended target views. Transitions between anatomically similar structures (e.g., LAA, LPV, or RPV $\rightarrow$ RV) produced nearly indistinguishable images, reflecting minimal prediction error.

Quantitative analysis (Table\,\ref{table:phantom_quantitative}) confirmed low pose errors across all classes, with slightly higher errors observed for RV and LV starting views, likely due to limited representation in the CARTO dataset. Importantly, these differences were not visually appreciable in the reconstructed US images (Figure\,\ref{fig:phantom}), demonstrating both accuracy and clinical relevance.

\begin{table}[t!]
    \centering
    \caption{Pose prediction errors for navigation from clinically defined views or from random views to clinically defined views. ([mm])}
    \resizebox{\columnwidth}{!}{%
        \begin{tabular}{c|c||ccccc}
            \toprule
            \multicolumn{2}{c}{} & \multicolumn{5}{c}{Target view} \\ \cmidrule{3-7}
            \multicolumn{2}{c}{} & RV  & LV & LAA & LPV & RPV \\ 
             \midrule
            \multirow{7}{*}[-0.5cm]{\rotatebox{90}{Current view}} &  RV  &   & 3.37 / 4.12 & 21.48  / 18.33  & 12.30  / 6.34  & 20.14 / 24.13  \\  \cmidrule{2-7} 
    		& LV  & 6.25  / 6.80  & 6.81  / 7.05  & 18.00  / 11.78  & 10.48 / 5.05 & 14.14  / 16.33 \\  \cmidrule{2-7} 
             & LAA  & 7.67 / 2.69 & 1.38 / 1.04 & 7.07 / 3.00  & 4.10 / 6.15  & 4.10  / 9.63  \\  \cmidrule{2-7} 
            & LPV  & 7.82 / 2.41  & 1.82 / 1.33 & 2.12 / 6.03 & 6.79  / 8.00  & 2.03  / 6.92 \\  \cmidrule{2-7} 
            & RPV  & 7.62 / 2.54 & 2.45 / 1.64 & 5.95  / 6.98  & 1.04 / 2.03 & 1.69  / 6.24  \\  \cmidrule{2-7}
             &  Random 1  &  7.76  / 2.24  & 0.63 / 5.13 & 8.13  / 13.72  & 1.95  / 6.29  & 9.83 / 16.86  \\  \cmidrule{2-7} 
    		& Random 2  & 7.38  / 2.25  & 2.47  / 1.30  & 5.48  / 6.79  & 3.97 / 7.84 & 2.29  / 7.17 \\  
            \bottomrule
        \end{tabular}
    }
    \label{table:phantom_quantitative}
\end{table}

\begin{figure}[t!]
  \center
	\includegraphics[width=\columnwidth]{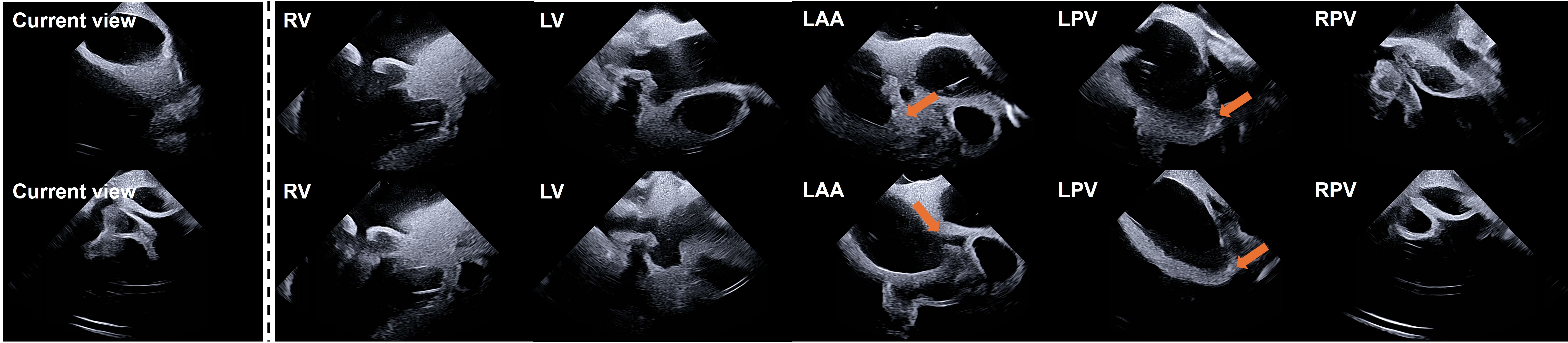}
	\caption{Representative results of the proposed method for navigation from random views to clinically defined views. The orange arrows indicate the LAA and LPV regions.}
	\label{fig:random_view}
\end{figure}

\paragraph{Random view--to--defined view}
We next evaluated navigation from randomly initialized views. Two starting configurations were tested: one intersecting the LA---a clinically relevant location for atrial procedures---and another positioned outside the LA. As shown in Figure\,\ref{fig:random_view}, the proposed method successfully guided the catheter to all designated targets. The resulting images closely matched the ground-truth views (``Current view'' column in Figure\,\ref{fig:phantom}), with consistently low positional and orientation errors (Table\,\ref{table:phantom_quantitative}).

\paragraph{Re-planning capability}
A key advantage of the proposed approach is its intrinsic re-planning mechanism. Because navigation relies exclusively on the current image input, the model can iteratively adjust its trajectory until the target view is reached. If a movement deviates from the intended path, the updated image automatically serves as input for generating corrective commands.

Across all test cases, the catheter reached the target within 1--3 iterations, requiring minimal corrective effort. Target attainment was determined using a reliability score, which increased as the catheter approached the target. Navigation was terminated once the reliability exceeded a threshold, typically 0.85--0.95. Because geometric distance-to-target is not directly available during ultrasound-only deployment, we use reliability as a practical convergence criterion rather than an explicit distance-based stopping rule. This threshold range was selected empirically from validation experiments, where successful stopping was consistently observed within this interval. This re-planning strategy was further validated in the in vivo animal study described in Section~\ref{sec:animal}.

\begin{figure}[t!]
    \centering 
    \includegraphics[width=0.9\columnwidth]{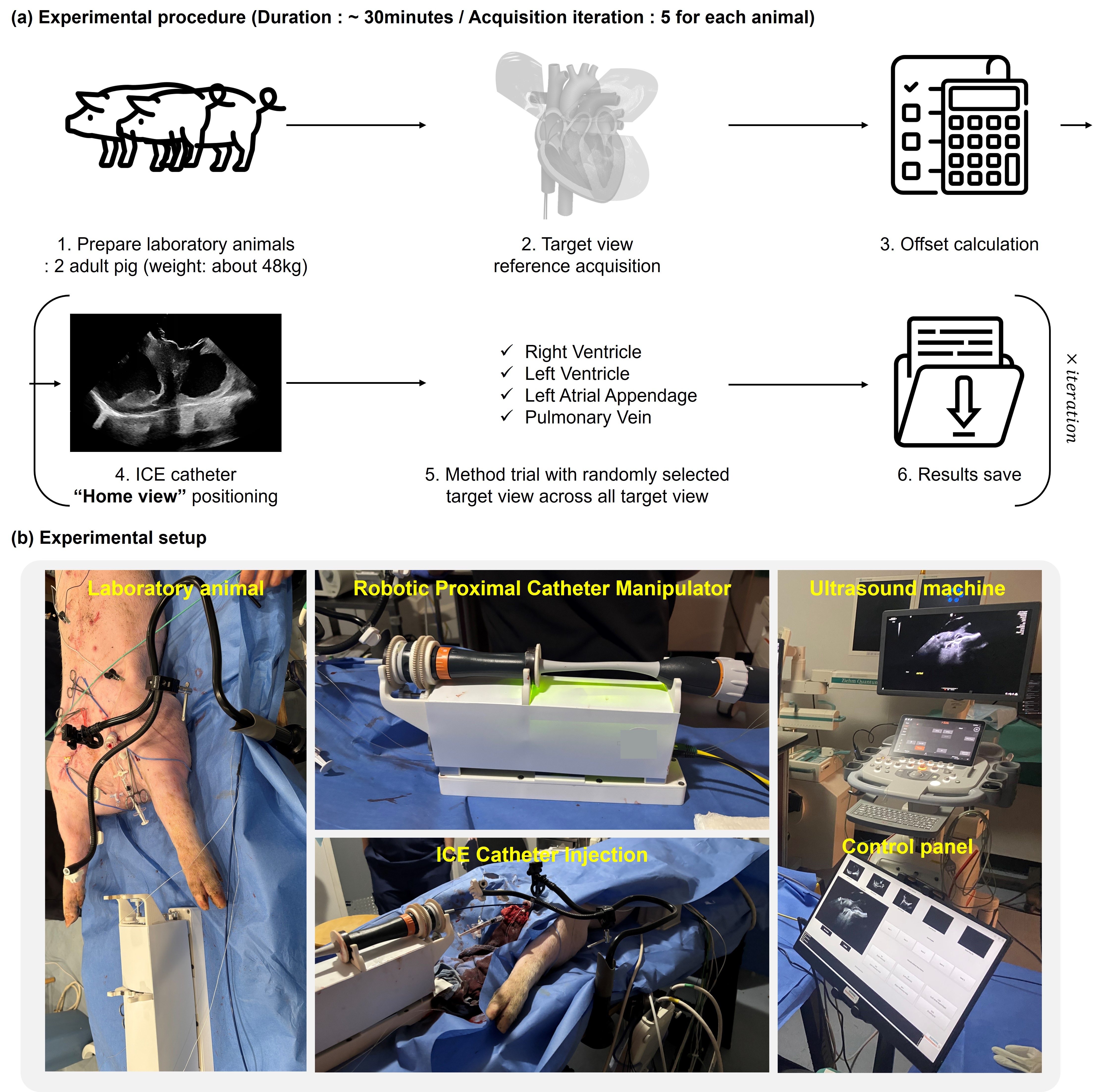}
    \caption{(a) Experimental procedure. Two laboratory animals were prepared, and target views were acquired to serve as reference data. After calculating the offset, testing began. The clinician positioned the ICE at the \textit{``Home view"} and triggered the system for each target view. The full image sequence and corresponding trajectory were recorded. This procedure was repeated five times for each animal. (b) Experimental setup. The left column shows the laboratory animal, the center column displays the robotic catheter manipulator (top) and the ICE catheter insertion status (bottom), and the right column presents the machine and control panel.}
    \label{fig:animal_setup}
\end{figure}

\begin{figure}[t!]
  \center
	\includegraphics[width=\columnwidth]{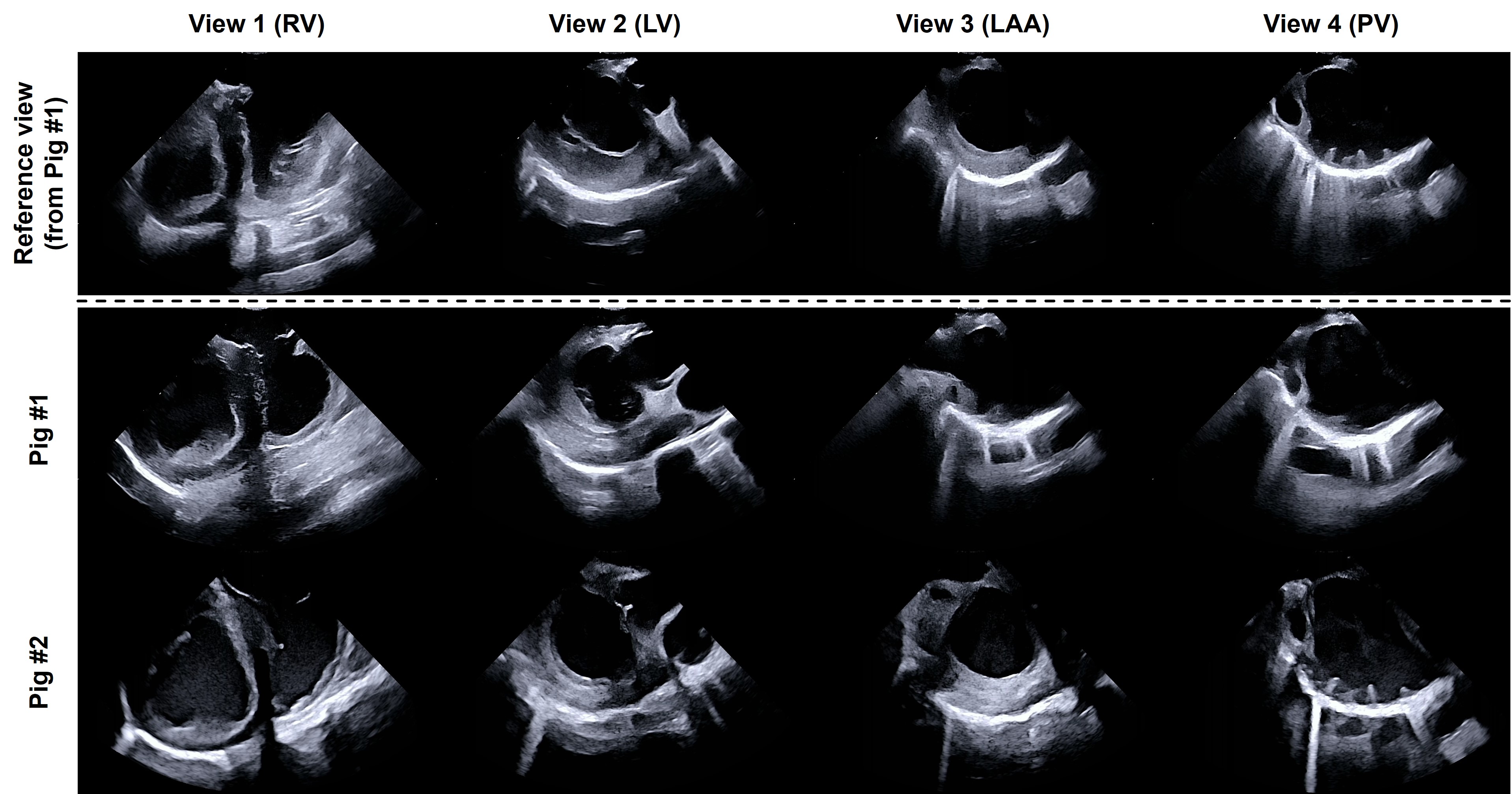}
	\caption{Representative results of the proposed navigation method in the cardiac anatomy of each pig. The first row shows the reference images obtained from the first pig. The second and third rows present the final images after navigation for each pig, respectively. Each column corresponds to a different target view.}
	\label{fig:animal_qualitative}
\end{figure}

\subsection{In Vivo Validation in Pigs}
\label{sec:animal}

\subsubsection{Experiment setup}
Two adult pigs (average weight: 52\,kg) were studied under general
anesthesia with continuous physiological monitoring.
All animal procedures were conducted in accordance with an IACUC protocol and standard animal-care procedures, with animal care provided by BioDevelopment Associates, LLC.

Vascular access was obtained through the femoral vein using a 9 Fr
introducer sheath, and the ICE catheter (AcuNav Crystal, Siemens
Healthineers) was advanced under fluoroscopic guidance into the right
atrium. An EM sensor provided ground-truth pose measurements for
evaluation only and was not available to the autonomous navigation
loop. A touchpad interface displayed the current ICE image and allowed
selection of predefined target views.

Clinician-acquired reference views were used as ground truth. Due to
porcine anatomical differences, evaluation was restricted to the RV,
LV, LAA, and pulmonary-vein views, and two clinicians independently
performed the reference acquisition.

Systematic differences between human and porcine anatomy resulted in
an approximately $25\text{--}30\degree$ rotational offset in target-view
orientation~\cite{lelovas2014porcineheart,shah2022humanpig,Naya2025echopig}.
A global rotational correction was therefore applied during porcine
evaluation. No AP/LR compensation was applied, contributing to the
larger translational errors reported in
Table~\ref{table:animal_quantitative}.

For each trial, the catheter was initialized at the home view and
automatically navigated to the selected target while ICE images and
motor trajectories were recorded. Navigation was repeated five times
per animal. The workflow and experimental setup are shown in
Fig.~\ref{fig:animal_setup}.

\subsubsection{Qualitative in vivo results}
As shown in Figure\,\ref{fig:animal_qualitative}, post-navigation
views closely matched the corresponding reference views across animals.
Despite inter-animal anatomical variability, the system consistently
reproduced the intended target-view appearance under in vivo conditions.

\subsubsection{Error analysis to ground-truth}
As mentioned previously, ground-truth EM measurements were obtained for each target view in each animal before autonomous testing. These measurements were used only as reference values for post hoc error analysis, not as inputs to the deployed navigation loop. The procedure was repeated five times for each animal.

\begin{table}[t]
    \centering
    \caption{Mean and standard deviation of EM pose errors for each trial in the in vivo study.}
    \resizebox{\columnwidth}{!}
    {%
        \begin{tabular}{c|c|c||cccc}
            \toprule
            \multicolumn{3}{c}{} & \multicolumn{4}{c}{Target view} \\ \cmidrule{4-7}
             \multicolumn{3}{c}{} & RV  & LV & LAA & LPV  \\ 
             \midrule
            \multirow{16}{*}[-0.5cm]{\rotatebox{90}{Current view}} &\multirow{8}{*}[-0.2cm]{\rotatebox{90}{Position [mm]}} &  \multirow{2}{*}{RV}  &  6.69  & 12.16 & 19.12  & 18.92  \\  
            & & & (2.98) & (2.46) & (3.71) & (3.23) \\ \cmidrule{3-7} 
    		& & \multirow{2}{*}{LV}  & 14.98  & 11.43  & 11.06  & 9.81  \\
            & &     & (3.83)  & (7.46)  & (7.51)  & (9.88)  \\  \cmidrule{3-7} 
            & & \multirow{2}{*}{LAA}  & 14.89 & 8.25 & 8.58  & 4.60  \\  
            & &  & (1.64) & (2.55) & (3.07)  & (1.99)  \\  \cmidrule{3-7} 
            & & \multirow{2}{*}{PV}  & 16.58  & 10.20 & 8.84 & 4.75   \\  
            & &   & (1.91)  & (2.66) & (2.55) & (2.45)   \\  \cmidrule{2-7} 
             & \multirow{8}{*}[-0.2cm]{\rotatebox{90}{Orientation [\degree]}} &  \multirow{2}{*}{RV}  & [18.72, 10.46, 3.90]  & [14.95, 4.17, 3.85] & [16.73, 12.61, 5.88]  & [18.68, 16.68, 15.10]  \\
             &  & & ([15.72, 4.97, 3.91])  & ([11.14, 3.08, 3.84]) & ([14.89, 4.43, 2.65])  & ([16.86, 4.40, 2.79])  \\ \cmidrule{3-7} 
    		& & \multirow{2}{*}{LV}  & [16.43, 19.05, 13.64]  & [16.88, 9.89, 14.23]  & [10.17, 3.73, 12.54]  & [15.39, 10.94, 9.21]  \\
            & &   & ([7.80, 20.39, 4.77])  & ([10.22, 10.51, 12.57])  & ([6.38, 3.12, 16.46])  & ([10.46, 13.53, 13.69])  \\ \cmidrule{3-7} 
             & & \multirow{2}{*}{LAA}  & [13.20, 15.60, 15.16] & [14.06, 8.11, 6.72] & [13.55, 5.84, 2.30]  & [15.36, 5.97, 1.72]  \\
             & &  & ([9.71, 3.33, 4.54]) & ([12.09, 1.93, 4.85]) & ([7.16, 3.85, 2.02])  & ([9.31, 4.88, 1.12])  \\ \cmidrule{3-7} 
            & & \multirow{2}{*}{PV}  & [14.53, 18.55, 20.36]  & [19.16, 14.76, 7.81] & [17.19, 11.91, 4.62] & [9.61, 2.54, 3.54]   \\ 
            & &  & ([23.54, 3.12, 2.45])  & ([9.77, 3.16, 2.36]) & ([10.84, 3.47, 3.94]) & ([7.39, 1.78, 3.01])   \\ 
            \bottomrule
        \end{tabular}
    }
    \label{table:animal_quantitative}
\end{table}

\begin{figure}[htbp]
  \center
	\includegraphics[width=\columnwidth, height=0.3\textheight]{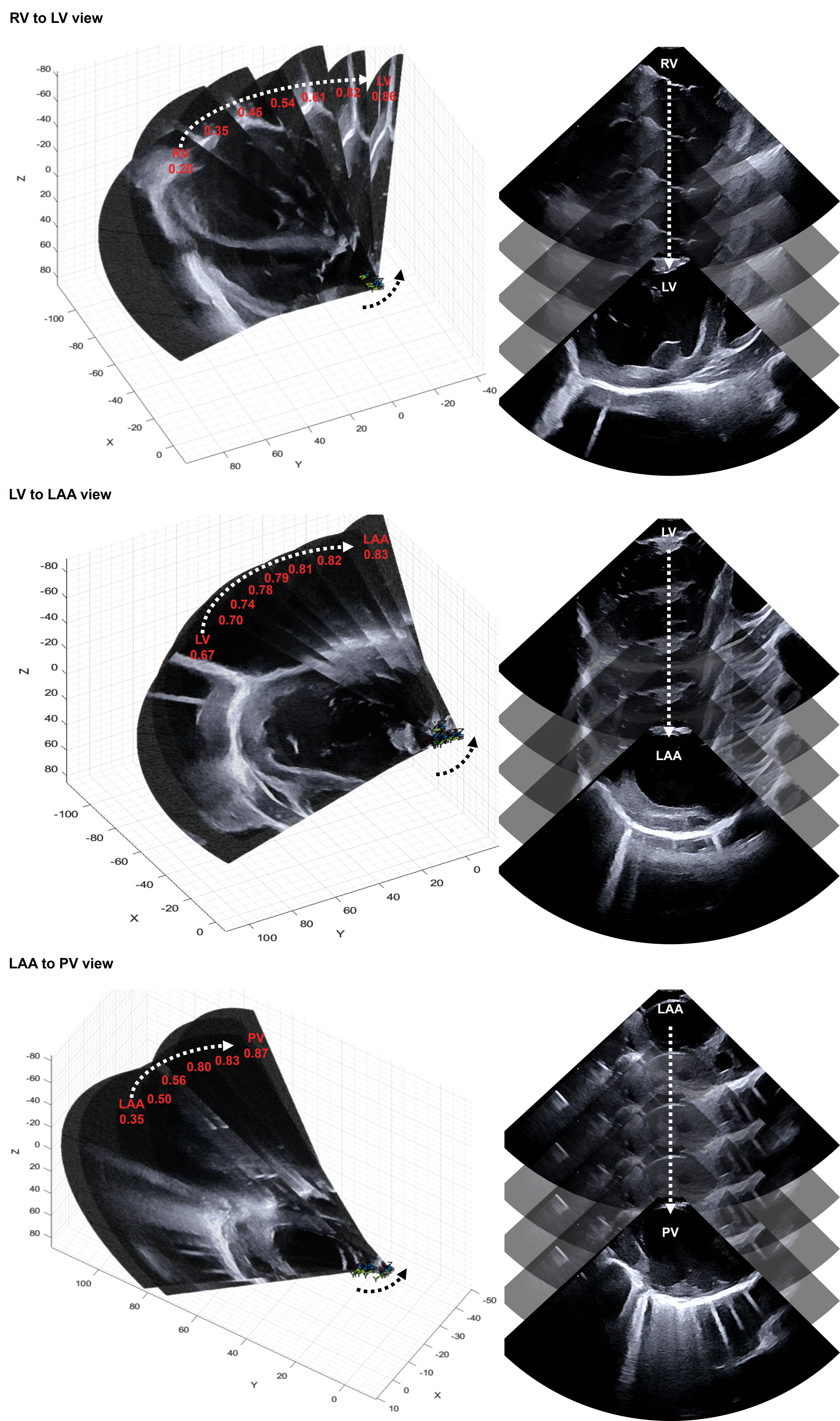}
	\caption{Reliability analysis for each movement: RV to LV, LV to LAA, and LAA to PV. Red indicates the reliability score, while the white and black arrows represent the catheter's movement and its fan, respectively.}
	\label{fig:animal_reliability}
\end{figure}

The average pose errors are summarized in Table\,\ref{table:animal_quantitative}.
The results show consistent target-view navigation across repeated trials,
with variations attributable to inter-animal anatomy and catheter motion.

\paragraph{Reliability analysis}

Following the CARTO-based analysis in Section\,\ref{sec:reliability_carto},
we evaluated reliability during in vivo navigation. As shown in
Figure\,\ref{fig:animal_reliability}, reliability increased as the view
approached the target across the evaluated trajectories. Although it does
not explicitly encode geometric distance, the score provided an empirical
convergence signal for stopping.

\paragraph{Single-frame vs. Multi-frame Analysis}

\begin{figure}[t!]
  \center
	\includegraphics[width=\columnwidth, height=0.3\textheight]{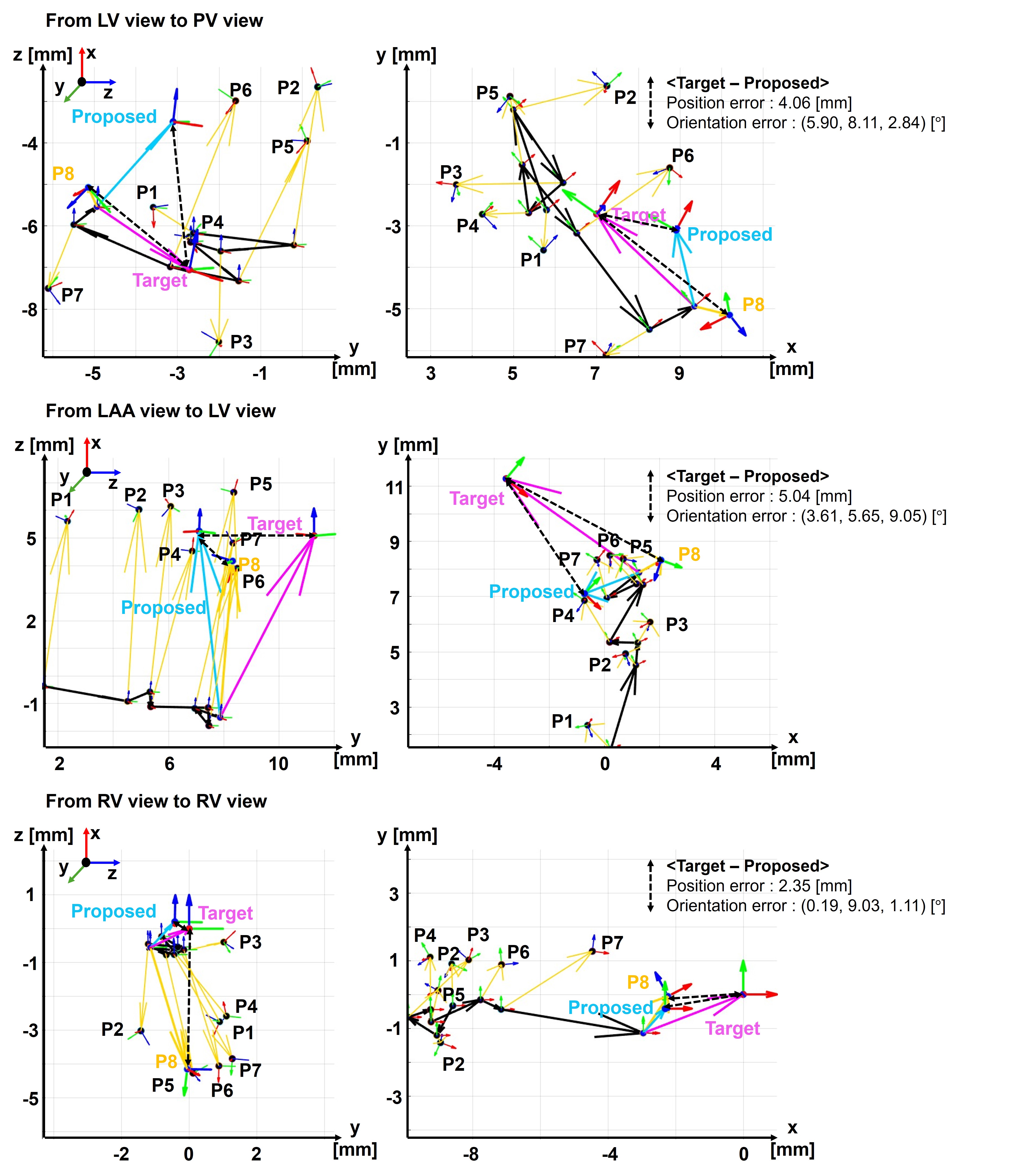}
	\caption{Comparison of single-frame and multi-frame analysis using in vivo pig data. Rows correspond to LV$\rightarrow$PV, LAA$\rightarrow$LV, and RV$\rightarrow$RV. Thin yellow arrows show single-frame predictions, with the thick yellow arrow indicating the final (8th) frame. Blue arrows represent multi-frame predictions, and pink arrows denote target poses. Continuous black arrows trace the catheter trajectory, while dotted black arrows indicate deviations from the targets.}
	\label{fig:animal_singlemulti}
\end{figure}

We compared single-frame and 8-frame pose predictions offline using
the recorded in vivo sequences. As shown in
Figure\,\ref{fig:animal_singlemulti}, single-frame predictions exhibited
greater frame-to-frame variability, whereas multi-frame predictions
were more stable and remained closer to the target poses. These results
demonstrate the benefit of temporal ultrasound information for reducing
motion-induced prediction variability.

\section{Conclusion \& Limitations}
\label{sec:conclusion}

We presented a closed-loop robotic system for autonomous acquisition of clinically defined ICE views from catheter-tip ultrasound. A modular perception-to-actuation framework combines target-conditioned view inference, catheter actuation mapping, and reliability-aware replanning without requiring external tracking or per-device calibration during deployment. Evaluation across retrospective clinical data, benchtop studies, a flow-driven cardiac phantom, and preclinical in vivo experiments demonstrated reproducible target-view acquisition under progressively realistic conditions.

The present study is limited to a predefined set of target views and preclinical validation, and the system has not yet been evaluated in human procedures. In addition, predictive reliability provides an empirical convergence measure rather than a formal safety guarantee. Future work will expand the target-view repertoire, improve robustness across anatomical and workflow variability, and evaluate the system in broader translational and clinical settings.

\section*{Acknowledgments}
The authors used Microsoft Copilot for language editing and
clarity improvement in selected portions of the manuscript.
The authors reviewed and verified all AI-assisted revisions
and take full responsibility for the content.

\bibliographystyle{IEEEtran}
\bibliography{reference}

\end{document}